\documentclass[conference]{IEEEtran}
\usepackage{times}
\usepackage{graphicx}
\usepackage{amsmath,amssymb}
\usepackage[numbers]{natbib}
\usepackage{multicol}
\usepackage{float}
\floatstyle{ruled}
\newfloat{algorithm}{tbp}{loa}
\floatname{algorithm}{Algorithm}
\usepackage[bookmarks=true]{hyperref}

\hypersetup{pdftitle={EnJade: Simulating Coupled Multi-Joint and Deformable Contact Dynamics}}

  \usepackage{microtype}
  \AtBeginDocument{\microtypesetup{activate=false}}
\def\PreprintAuthors{Haizhou Zhao, Dian Yu, Ludovic Righetti, Majid Khadiv}
\def\PreprintByline{%
  \IEEEauthorblockN{Haizhou Zhao$^{1,2}$ \qquad Dian Yu$^{2}$ \qquad Ludovic Righetti$^{1,3}$ \qquad Majid Khadiv$^{2}$}
  \IEEEauthorblockA{$^{1}$New York University, USA \quad
    $^{2}$Technical University of Munich, Germany \quad
    $^{3}$ANITI, Toulouse, France}}
\def\PreprintFunding{This work was supported in part by the US National Science Foundation
under Grants 2222815 and 2315396, by gifts from Wandercraft, Ultra,
NVIDIA, Infinite Machines and in part by the French AI Interdisciplinary
Institute ANITI. ANITI is funded by the France 2030 program under Grant
Agreement number ANR-23-IACL-0002.}
  \hypersetup{pdfauthor={\PreprintAuthors},hidelinks}
  \author{\PreprintByline}

\begin{document}
\title{EnJade: Simulating Coupled Multi-Joint and Deformable Contact Dynamics}
\maketitle

\begin{abstract}
Physics simulation underpins reinforcement learning and agentic robotics.
Training and evaluating manipulation policies requires plausible contact
with deformable objects at a limited cost per step. Global truncation
can require successive updates to resolve multiple impacts, while local
truncation can suppress feasible motion between neighboring bodies.
We propose EnJade, a robotics-oriented simulator that retains the motion
predicted by implicit dynamics and jointly selects admissible rigid and
deformable displacements under contact and joint constraints.
Our experiments show that EnJade can produce physically plausible motion
that respects contact constraints within a fixed computational budget.
\mbox{Code: \url{https://github.com/HaizhouZ/enjade}.}
\end{abstract}
\IEEEpeerreviewmaketitle

\section{Introduction}
Large-scale robot learning relies on parallel simulation across many environments to generate training data~\citep{deshpande2026molmobot}.
In agentic robotics, the simulator also provides feedback on proposed
designs, such as rewards generated and evaluated by
Eureka~\citep{ma2024eureka}. In practice, researchers often limit solver iterations
to generate more trajectories for learning and planning at the cost of
some numerical accuracy. In common rigid-body tasks, relatively few degrees
of freedom make direct dynamics solves tractable on a modest budget~\citep{carpentier2024contact}.
With soft contact in MuJoCo~\citep{todorov2014convex}
or hard contact in RaiSim~\citep{hwangbo2018contact}, solvers often
converge to sufficient accuracy to preserve contact geometry.
For deformable objects, direct factorization becomes prohibitively
expensive at practical mesh resolutions, and iterative methods may
not reach this accuracy within the same budget.
Although approximate dynamics may suffice for robotic simulation, errors in contact geometry can lead to qualitatively incorrect and persistent physical outcomes.
For example, a fingertip that penetrates a sheet may retain it by friction
on the opposite face, making an infeasible grasp appear successful.

For hyperelastic bodies, \citet{zeng2025fast} combine projective dynamics
with a nonsmooth contact solver. FLASH builds on this formulation and
uses inverse mass to approximate the inverse dynamics operator in the
contact Schur complement~\citep{luo2026flash}. Standard projective dynamics
directly supports only finite-element energies expressible as sums of
squared distances to constraint sets~\citep{bouaziz2014projective}, while the inverse dynamics operator is not generally accessible for ordinary deformable models.
Vertex block descent (VBD) uses a multi-colored Gauss--Seidel (GS) scheme
for GPU parallelism~\citep{chen2024vbd}.
Augmented VBD (AVBD) extends this scheme with an augmented Lagrangian
to handle stiff constraints and contacts~\citep{giles2025avbd}.
In these GS methods, long-range coupling may require several sweeps to resolve.

\begin{figure}[!t]
  \centering
  \includegraphics[width=\columnwidth]{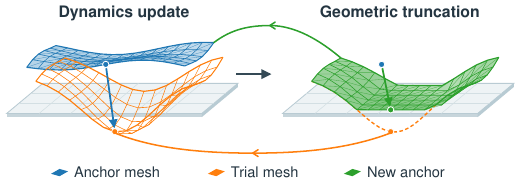}
  \caption{One EnJade iteration. Truncation maps the trial displacement to an admissible anchor displacement. In the next iteration, contact geometry is evaluated at the updated anchor (green to blue), and the full trial initializes the dynamics solve (gold to gold).}
  \label{fig:enjade-overview}
\end{figure}

Despite these works on accelerating computation of the deformable dynamics,
the proposed motion is not guaranteed to preserve contact geometry. Incremental potential contact (IPC) combines
a contact barrier with continuous collision detection (CCD) along the
proposed update~\citep{li2020ipc,li2021cipc}. Truncating the entire update
at the first impact can delay the discovery of subsequent contacts, a
phenomenon known as \emph{time-of-impact locking} (TOI locking). Barrier-free IPC retains
the full dynamics iterate for contact discovery while advancing a separate
feasible configuration by CCD~\citep{zheng2026barrierfree}, allowing the
dynamics solver to make progress beyond the first impact within the same
time step.
Under a finite iteration budget, however, the dynamics solver may leave
some contact violations unresolved. A single such contact can still limit
the CCD step for the entire system and cause TOI locking.

Local truncation allows regions unaffected by the earliest impact to
advance beyond the common step fraction imposed by global CCD.
Offset Geometric Contact (OGC) bounds each vertex's displacement using
local surface separation~\citep{chen2025ogc}. The isotropic bound restricts tangential displacement even when only the
normal clearance decreases.
Its planar variant, Divide and Truncate (DAT), addresses this locking
by bounding motion toward a separating plane while allowing sliding
parallel to it~\citep{chen2026dat}.
In parallel DAT, however, displacement bounds are fixed at the start of each
sweep. As neighbors move apart, these bounds can still suppress feasible
coordinated motion. Additionally, applying standard DAT independently to the links of an
articulated robot can violate the joint constraints.

Our goal is to preserve the geometric and physical plausibility
of contact while approximating elastic dynamics within a fixed
computational budget per time step.
In this work, we propose \textbf{EnJade} (Simulation \textbf{En}gine for
Multi-\textbf{J}oint \textbf{A}nd \textbf{De}formable Contact Dynamics),
a GPU simulator that jointly
truncates the motion of deformable and articulated bodies under contact
and joint constraints (Fig.~\ref{fig:enjade-overview}). Our contributions are as follows.
\begin{itemize}
  \item We show that penetration-free simulation is critical for
  physically plausible contact between articulated robots and deformable objects.

  \item We analyze how the original DAT sweep \cite{chen2026dat} can cause locking and propose methods to recover coupled motion.
  
  \item We extend DAT to multi-joint articulated bodies with bounded joint errors, and unify it with naive DAT for deformable bodies by formulating displacement truncation as a joint- and contact-constrained Linear Program (LP).
  We then develop EnJade based on the dual-state scheme~\citep{zheng2026barrierfree}:
  we replace global CCD with a hybrid combination of multiple DAT sweeps
  and a final LP solve to mitigate TOI locking, and replace the frictional
  potential with hard frictional contact by enforcing complementarity
  conditions on the contact inequalities.
\end{itemize}

Our experiments show that, within a fixed computational budget, EnJade produces physically more plausible contact motion than the state-of-the-art robotic simulators and achieves higher throughput for policy learning and planning.

\section{Coupled Contact Dynamics}
\subsection{Variational Implicit Euler}
The conservative, frictionless implicit Euler step solves~\citep{li2020ipc}
\begin{equation}
  \mathbf q_{n+1}\in\operatorname*{arg\,min}_{\mathbf q\in\mathcal Q}
  \left\{\frac{1}{2h^2}\|\mathbf q-\widehat{\mathbf q}\|_{\mathbf M}^2
  + U(\mathbf q)\right\},
  \label{eq:ie-problem}
\end{equation}
where $\mathbf q$ denotes the deformable vertex positions and rigid-link
maximal coordinates, and $\widehat{\mathbf q}$
denotes the inertial prediction from configuration $\mathbf q_n$ and
velocity $\mathbf v_n$ over a step of size $h$.
The generalized mass matrix $\mathbf M$ defines the norm
$\|\mathbf z\|_{\mathbf M}^2=\mathbf z^{\mathsf T}\mathbf M\mathbf z$.
The potential $U$ includes elasticity and applied loads, and $\mathcal Q$
denotes the set of configurations satisfying prescribed motion, joint
constraints, and hard contact. 

\subsection{Normal Contact with a Compliant Layer}
\begin{figure}[!t]
  \centering
  \includegraphics[width=\columnwidth]{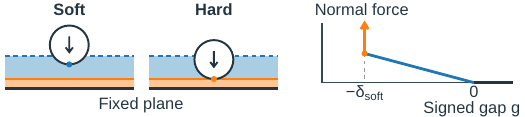}
  \caption{Normal force versus signed gap. The dashed surface marks initial
  contact. The compliant layer (blue) extends to the hard boundary (gold).}
  \label{fig:normal-contact-law}
\end{figure}

Hard normal contact satisfies either the Fischer--Burmeister (FB) or
the min-map equation~\citep{macklin2019nonsmooth,zeng2025fast},
\begin{align}
  \phi_{\mathrm{FB}}(g,s\lambda_n)
    &=\sqrt{g^2+(s\lambda_n)^2}-g-s\lambda_n=0, \\
  \phi_{\min}(g,s\lambda_n)&=-\min(g,s\lambda_n)=0,
\end{align}
where $g$ denotes the signed normal gap, $\lambda_n\geq0$ the normal
force, and $s>0$ the local normal compliance estimated from the diagonal
dynamics blocks. The gap is positive at separation and zero at initial
contact. For a compliant layer, the gap argument becomes
$g+\min(0.01s\lambda_n,\delta_{\mathrm{soft}})$, where
$\delta_{\mathrm{soft}}$ denotes the layer thickness.
Within the layer, $\lambda_n=-g/(0.01s)$. At the hard boundary,
the gap remains fixed under additional normal load (Fig.~\ref{fig:normal-contact-law}).
Setting $\delta_{\mathrm{soft}}=0$ recovers hard contact.

\begin{figure*}[!t]
  \centering
  \includegraphics[width=\textwidth]{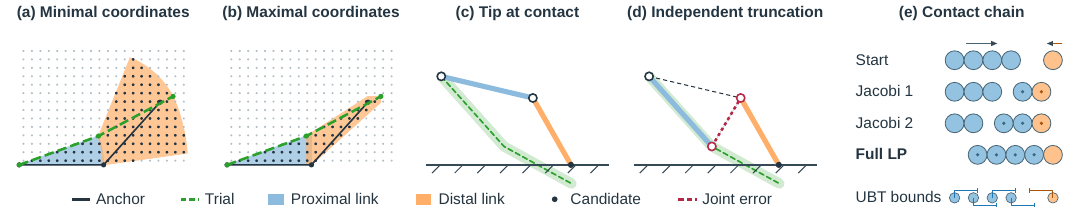}
  \caption{Displacement truncation at joints and contacts.
  (a,b) Minimal-coordinate and per-link Cartesian bounds contain 105 and 40 of the same 280 obstacles.
  (c,d) The distal tip contacts the ground. Red marks the resulting joint position error under independent link truncation.
  (e) Each sphere has a trial displacement of twice the initial gap. Dots indicate nonzero accepted displacement, and caps denote individual upper bounds.
  Jacobi advances one additional sphere on its second sweep. The coupled LP assigns the gap to the blue chain.}
  \label{fig:truncation-geometry}
\end{figure*}

\subsection{Tangential Friction}
Coulomb friction satisfies the maximum-dissipation principle,
\begin{equation}
  \boldsymbol{\lambda}_t \in
  \operatorname*{arg\,min}_{\mathbf f\in\mathbb R^2,\;\|\mathbf f\|_2\leq\mu\lambda_n}
  \mathbf f^{\mathsf T}\Delta\mathbf r_t,
\end{equation}
where $\boldsymbol{\lambda}_t$ denotes the tangential contact force,
$\mathbf f$ a candidate force, and $\Delta\mathbf r_t$ the relative
tangential displacement over the step. All three are expressed in an
orthonormal basis of the tangent plane. The friction coefficient $\mu$
and normal force $\lambda_n$ determine the radius of the Coulomb disk.

\subsection{Dual-State Scheme}\label{sec:dual-state}
Following barrier-free IPC~\citep{zheng2026barrierfree}, we maintain a
\emph{trial}, the current dynamics iterate, and an \emph{anchor}, the last
configuration accepted by truncation (Sec.~\ref{sec:truncation}). Each dynamics step proceeds as follows:
\begin{enumerate}
  \item At the anchor, compute the contact normals and tangent planes.
  \item Linearize the dynamics at the trial using the anchor contact
  frames. Apply symmetric positive definite (SPD) projection to the elastic Hessians~\citep{zheng2026barrierfree}
  and eliminate contact forces to assemble the primal Schur complement.
  \item Solve the resulting SPD system by
  preconditioned conjugate gradients (PCG) with a block Jacobi preconditioner.
  \item Update the trial. Recover each contact force by substituting the
  relative displacement correction into the linearized contact equation.
  Clamp the normal force $\lambda_n$ to be nonnegative, then project
  the tangential force onto the disk of radius $\mu\lambda_n$.
\end{enumerate}

\section{Truncation-based Penetration Handling}\label{sec:truncation}

Whereas a CCD line search limits the entire trial displacement to a
common step at first impact~\citep{li2020ipc}, local truncation allows
links and deformable vertices to retain different fractions of their
trial motion. Regions unaffected by the impact can thus advance farther.
We choose these fractions jointly to recover a feasible configuration
while discarding as little trial motion as possible. With contact
linearized at the anchor, this proximal approximation can take the form
of a linear program,
\begin{subequations}\label{eq:dat-proximity}
\begin{align}
 \underset{\boldsymbol\alpha}{\operatorname{maximize}}\quad
 & \mathbf w^{\mathsf T}\boldsymbol\alpha
     \label{eq:dat-progress}\\
 \text{subject to}\quad
 & \mathbf n^{\mathsf T}\bigl(\mathbf r_j(\boldsymbol\alpha)
        -\mathbf r_i(\boldsymbol\alpha)\bigr)\leq \delta_{\mathrm{DAT}}
     \label{eq:dat-contact}\\
 & \mathbf A_{\rm joint}\boldsymbol\alpha\leq\mathbf b_{\rm joint}
     \label{eq:dat-joint}\\
 & \min(\mathbf 0,\mathbf d_i)\leq\mathbf r_i(\boldsymbol\alpha)
     \leq\max(\mathbf 0,\mathbf d_i),\label{eq:vertex-box}\\
 & \mathbf 0\leq\boldsymbol\alpha\leq\mathbf 1,
     \label{eq:dat-box}
\end{align}
\end{subequations}
where $\boldsymbol\alpha$ denotes the motion fractions and
$\mathbf w\geq\mathbf 0$ their objective weights. At vertex $i$,
$\mathbf d_i$ denotes the trial displacement and
$\mathbf r_i(\boldsymbol\alpha)=\mathbf D_i\boldsymbol\alpha$ the accepted
displacement. For a fixed trial, the columns of the displacement Jacobian
$\mathbf D_i$ are the vertex motion modes.

Following planar DAT~\citep{chen2026dat}, constraint~\eqref{eq:dat-contact}
bounds approach along the contact normal. Here $\mathbf n$ points from
endpoint $j$ to endpoint $i$ at the anchor, and $\delta_{\mathrm{DAT}}$ denotes
the maximum relative normal approach. The row Jacobian is
$\mathbf n^{\mathsf T}(\mathbf D_j-\mathbf D_i)$.
Vertex--triangle and edge--edge candidates yield up to three and four
endpoint-pair rows, respectively. Together these rows define the
linearized admissible set $\boldsymbol U$. In~\eqref{eq:dat-joint},
$\mathbf A_{\rm joint}$ denotes the matrix of signed joint-residual
Jacobians and $\mathbf b_{\rm joint}$ the corresponding residual margins
at the anchor.
Our simplex solver updates the basis inverse directly at each pivot,
avoiding the KKT matrix factorizations commonly required by direct
implementations of interior-point methods and active-set Quadratic Program (QP) solvers.

\subsection{Linear Joint Constraints in ABD Maximal Coordinates}
Fractions applied to joint displacements bound motion in joint space.
For example, in a straight two-link arm rotating only at the shoulder,
the distal tip moves even though the elbow angle remains constant.
Independent joint fractions can also enlarge the collision search region.
In Fig.~\ref{fig:truncation-geometry}a,b, the two rotations nearly cancel
at the tip. The search region nevertheless includes the tip positions
attained by each rotation individually.

In affine body dynamics (ABD)~\citep{lan2022abd}, a link maps a
material coordinate $\mathbf X$ to $\mathbf p+\mathbf A\mathbf X$,
where $\mathbf p$ is its translation and $\mathbf A$ its linear map.
Their changes $\Delta\mathbf p,\Delta\mathbf A$ give point displacement
$\Delta\mathbf p+\Delta\mathbf A\,\mathbf X$. Equation~\eqref{eq:vertex-box} bounds each vertex between its anchor and
trial coordinates. The convex hull of two endpoint boxes thus encloses
the link segment for all admissible displacements of its endpoints
(Fig.~\ref{fig:truncation-geometry}b).

Independent link truncation can violate joint constraints. For example,
in Fig.~\ref{fig:truncation-geometry}c,d, ground contact limits the
displacement of the distal link. Independent link updates therefore yield distinct positions for the
elbow joint origin on the two links.
For revolute joints, the joint origin and axis are fixed in each
link's material frame. The ABD map thus gives each component $e$ of their
mismatch as an affine function of $\boldsymbol\alpha$.
This affine dependence allows joint and contact constraints to be
expressed in a single LP over the motion fractions, enabling the
parallel dual simplex solve described in Sec.~\ref{sec:dual-simplex}.
For anchor residual $e_{\rm anchor}$ and tolerance $\epsilon$,
the two signed inequalities in~\eqref{eq:dat-joint} impose
$|e|\leq\max(\epsilon,|e_{\rm anchor}|)$. The anchor therefore remains
feasible even when its residual already exceeds tolerance.

\subsection{Mitigating Locking with Block-Jacobi DAT}
A single DAT sweep~\citep{chen2026dat} can be viewed as a Jacobi
approximation to~\eqref{eq:dat-proximity}. A single sweep can lock coupled motion.
In Fig.~\ref{fig:truncation-geometry}e, the trailing sphere remains
blocked by its neighbor's initial position even as the neighbor moves away.
To mitigate locking, we repeat the block Jacobi update with the trial held fixed, starting
from the feasible anchor ($\boldsymbol\alpha=\mathbf 0$). In each sweep, the
displacements from the previous sweep determine how much contact clearance
each incident block may use. Joint DAT and point DAT update link and
vertex motion fractions in parallel using these local bounds. Specifically, each joint DAT sweep
enforces the joint constraints either through a small primal simplex to solve the joint part of \eqref{eq:dat-proximity} or a single Jacobi step with the joint error bound \eqref{eq:dat-joint}.

\subsection{Resolving Coupled Motion with Full DAT}\label{sec:dual-simplex}
A finite number of block Jacobi sweeps can still leave feasible motion unused. Dual simplex
recovers the optimum of the coupled LP~\eqref{eq:dat-proximity}.
The upper bounds give a dual-feasible initial basis for nonnegative
weights. Pivots restore primal feasibility while maintaining dual
feasibility~\citep{lemke1954dual}, in parallel across independent blocks.
Following multiple pricing and dual suboptimization~\citep{maros2001pricing,huangfu2018parallel},
each block tests several directions in one row scan, accepts compatible
pivots together, and updates its resident basis inverse.

\subsection{Hybrid DAT: The Cost--Accuracy Trade-off}
Hybrid DAT advances the anchor by Block-Jacobi DAT at intermediate
iterations and by Full DAT at the final iteration.

Both Jacobi and the full LP can use \emph{upper-bound tightening} (UBT)
as a presolve. UBT combines selected pairs of
inequalities sharing a variable by a restricted form of
Fourier--Motzkin elimination~\citep[Sec.~12.2]{schrijver1986theory}.
With nonnegative weights, a vector of valid upper bounds is optimal
if it satisfies all original contact, joint, and box rows. For example,
in Fig.~\ref{fig:truncation-geometry}e at their respective upper bounds, each
opposing sphere advances by the initial gap. Their combined approach
therefore violates the shared contact bound. The final solve checks any rows omitted from its working
set before accepting the solution.

\section{Overall Algorithm}
Algorithm~\ref{alg:time-step} initializes the trial at the inertial target.
Each dynamics step refines the full trial using contact geometry at
the current anchor. Block-Jacobi DAT advances the anchor between
iterations. Full DAT gives the final configuration, from which the
velocity is computed. Starting the trial at the previously accepted
configuration produced more locking in our experiments.
\begin{algorithm}[!t]
\caption{One EnJade step}\label{alg:time-step}
\textbf{Input:} $(\mathbf q_n,\mathbf v_n)$, step size $h$, iterations $K\geq1$.\\
\textbf{Output:} $(\mathbf q_{n+1},\mathbf v_{n+1})$.
\begin{tabbing}
\hspace{1.6em}\=\hspace{1em}\=\hspace{1em}\=\kill
1\>Anchor $\gets \mathbf q_n$, trial $\gets\widehat{\mathbf q}$.\\
2\>Advance anchor by joint DAT on the prediction.\\
3\>\textbf{for} $k=1,\ldots,K$ \textbf{do}\\
4\>\>Update trial and forces as in Sec.~\ref{sec:dual-state}.\\
5\>\>\textbf{if} $k<K$ \textbf{then}\\
6\>\>\>Advance anchor by Block-Jacobi DAT.\\
7\>Advance anchor by Full DAT.\\
8\>$\mathbf q_{n+1}\gets$ anchor, $\mathbf v_{n+1}\gets(\mathbf q_{n+1}-\mathbf q_n)/h$.
\end{tabbing}
\end{algorithm}
For each anchor update, a bounding volume hierarchy selects candidate
pairs using motion bounds from the current anchor to the updated trial.

\section{Results and Discussion}
\noindent\textbf{Experimental protocol.}
We used an NVIDIA RTX 4060 Laptop GPU and CPU workers for SuperDex. EnJade uses CuTe DSL and CUDA.
EnJade (CCD) advances the anchor with libuipc's additive CCD
(ACCD)~\citep{li2021cipc} in place of Hybrid DAT.
Each task uses a common mesh, nominal material parameters, and frame duration.
EnJade, SolverFBA (Full~\citep{zeng2025fast} and Lite~\citep{luo2026flash}), and SuperDex~\citep{mochi2026} use one deformable step per frame with the same iteration budget as FLASH~\citep{luo2026flash} (five outer and ten inner iterations).
Without displacement truncation, neither SolverFBA nor SuperDex guarantees nonpenetration.
In the contact-space Schur complement, SolverFBA Lite approximates the inverse energy Hessian with the inverse mass matrix for faster simulation.
MuJoCo + FBA uses MuJoCo for rigid dynamics. Batched SolverFBA Lite uses MuJoCo Warp.
We extend Newton's original VBD + DAT~\citep{newton2025} to AVBD + DAT and run ten substeps of ten sweeps each.\footnote{Source revisions (upstream bases for modified solvers): PranaLabs/newton \texttt{0d6bb6fa} (native FBA), \texttt{cd5b7049} (Wuji baselines on that fork); Newton \texttt{e6ea232a} (Franka AVBD, Franka coupler, and soft-body AVBD extension), \texttt{9c28c80} (box AVBD); SuperDex \texttt{1d715094}; MuJoCo 3.17.0 \texttt{800a109a} (Wuji).}

\subsection{Cloth grasping}
\label{sec:cloth-grasping}
Franka grasps a corner of a 37\,cm square cloth ($41\times41$ vertices)
lying flat on a table and folds the cloth in half.
Our 120\,Hz trials share fingertip geometry, nominal friction, downward wrist loading, and a peak inward preload of 2\,N per finger. The baselines use closed-loop tilt control. EnJade schedules the preload for each finger.
SolverFBA Lite and MuJoCo + FBA use eight rigid substeps per cloth step.

Table~\ref{tab:cloth-throughput} sums steps/s across parallel environments during closure and the first second of transport.
In SolverFBA Lite, both fingers lost contact load before lift.
EnJade achieved substantially higher throughput.

\begin{figure}[!t]
  \centering
  \includegraphics[width=\columnwidth]{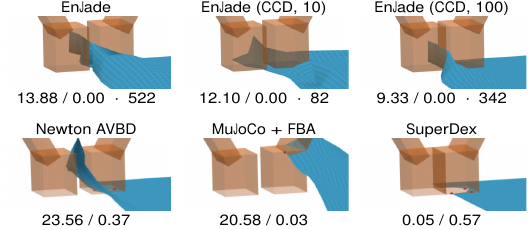}
  \caption{Closure. Crest height / penetration (mm) and rest area
  (mm$^2$) above the fingertips ($20\times40$\,mm window). CCD labels give PCG counts.}
  \label{fig:grasp-closure}
\end{figure}
\begin{figure}[!t]
  \centering
  \includegraphics[width=0.97\columnwidth]{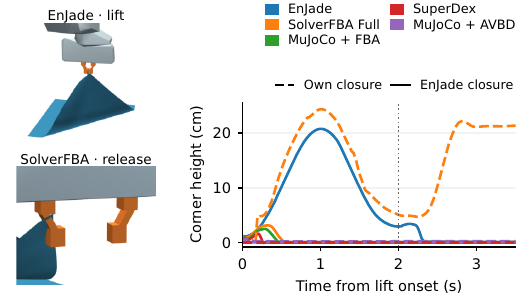}
  \caption{First-fold transport from the EnJade grasp (solid) or each
  solver's own grasp (dashed). The vertical line marks gripper opening.}
  \label{fig:first-fold}
\end{figure}
\begin{table}[!t]
\centering
\caption{Cloth throughput (total environment steps/s) for 1/4/8/16 environments. Dash: no lift.}
\label{tab:cloth-throughput}
\scriptsize
\setlength{\tabcolsep}{1.6pt}
\begin{tabular*}{\columnwidth}{@{\extracolsep{\fill}}lccccc@{}}
\hline
Phase & EnJade & FBA Full$^*$ & FBA Lite & AVBD & SuperDex \\
\hline
Crease & 289/710/872/967 & 6 & 24/89/140/207 & 33/97/146/170 & 102/242/207/185 \\
Transport & 175/502/663/726 & 12 & --- & --- & --- \\
\hline
\end{tabular*}\par
\raggedright $^*$The official SolverFBA Full folding example supports only one environment.
\end{table}
\subsubsection{Crease formation}
EnJade formed a crease without any sampled cloth vertex entering a finger
(Fig.~\ref{fig:grasp-closure}). At lift onset, EnJade gathered substantially more cloth than EnJade (CCD).
Increasing the CCD variant's PCG budget tenfold narrowed this gap. AVBD lifted the cloth by normal forces alone when finger--cloth friction was disabled. In both AVBD and MuJoCo +
FBA, penetration was deeper during closure than at the final grasp pose.
In SuperDex, the fingers penetrated the sheet and formed little crease.

\subsubsection{First-fold transport}
In Fig.~\ref{fig:first-fold}, only EnJade retained the common crease through
transfer despite similar wrist heights. With their own grasps, AVBD and
SuperDex lost the corner during lift, whereas in SolverFBA Full the cloth
remained caught on a finger after release.

\subsection{Cloth under impact}
\label{sec:box-impact}
\begin{figure}[!t]
  \centering
  \includegraphics[width=0.97\columnwidth]{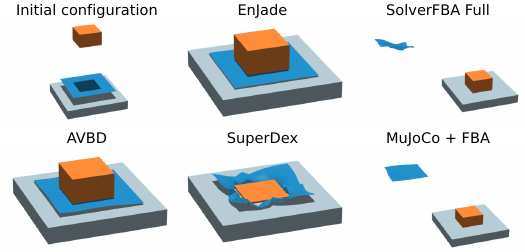}
  \caption{Initial configuration and impact outcomes. Snapshots show EnJade at 1.54 s, FBA Full at 0.20 s, AVBD at 2 s, and SuperDex and MuJoCo + FBA at 0.13 s.}
  \label{fig:box-drop}
\end{figure}

We simulate the impact at 100\,Hz. A 10\,kg box strikes a 50\,mm sheet ($E=100$\,kPa, thickness 1\,mm)
on a free 5\,kg plate (Fig.~\ref{fig:box-drop}). In SuperDex the sheet
penetrated the plate before impact. Both FBA variants ejected the sheet
laterally. In SolverFBA Full, the closest face for cloth vertices inside
the upper box changed from the underside to a side face. The resulting
normal impulse was directed outward and was only partly offset by friction.
The sheet curled upward after losing support. A MuJoCo + FBA replay also
showed side-face contacts, but the net outward impulse came from tangential
forces. In AVBD, box--ground truncation prevented the plate corners from
crossing the ground. A cloth corner remained raised. In EnJade the sheet settled nearly flat between the two bodies.

\subsection{Dexterous grasp of a tetrahedral ball}
\begin{figure}[!t]
  \centering
  \includegraphics[width=0.97\columnwidth]{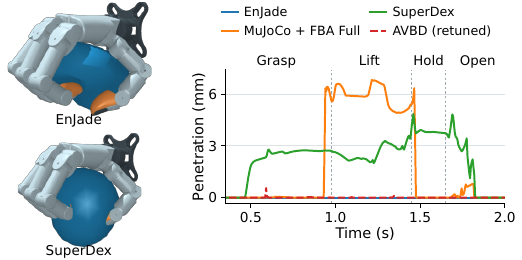}
  \caption{EnJade and SuperDex grasps during the hold, viewed from the
  same angle. Curves show the maximum depth of a ball vertex inside
  a hand link at each recorded frame.}
  \label{fig:wuji-grasp}
\end{figure}

At 200\,Hz, a position-controlled Wuji hand lifts an 88\,mm ball from the ground and releases it. The ball has 627 tetrahedra
(Young's modulus 18\,kPa, Poisson's ratio 0.485).
In EnJade, the ball flattened under the fingers and expanded laterally
during the hold, then recovered its nearly spherical shape after release.
No surface intersections were detected at recorded frame ends.
Both SuperDex and MuJoCo + FBA lifted the ball despite penetration
(Fig.~\ref{fig:wuji-grasp}). In SuperDex, vertices remained inside the
hand throughout the hold. In MuJoCo + FBA, penetration peaked during lift.
In AVBD, the ball oscillated during closure and slipped relative to the
palm before opening. In replays initialized from the same state
during compression, disabling normal contact damping
reduced frame-to-frame reversals in edge-length change more than disabling
ball-side truncation.

\begin{figure}[!t]
  \centering
  \includegraphics[width=0.97\columnwidth]{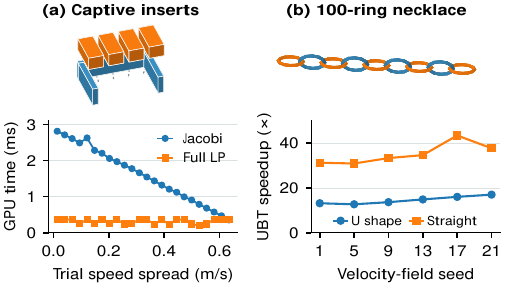}
  \caption{GPU timings exclude collision search. (a) Carrier runtime for full LP and Jacobi at 99\% of the reference objective. (b) Jacobi speedup with UBT on the necklace.}
  \label{fig:carrier-lock}
\end{figure}
\subsection{Coupled motion under truncation}
The four inserts form a contact chain between the carrier's rear and
front walls (Fig.~\ref{fig:carrier-lock}a). Both walls share one rigid-body
displacement, so the contact bounds form a cycle. With bounds computed
from the preceding sweep, Jacobi without presolve accepted 2\% of a common
translation after eight sweeps and 25\% after 100. The full LP preserved every
gap by moving all five bodies together and was faster on 23 of 24
nonuniform trials.

We sampled six trial velocity fields for each pose of a 100-ring necklace.
UBT certified optimality without Jacobi sweeps in every trial.
The speedup was greater in the straight pose, where Jacobi alone
required far more sweeps than in the U-shaped pose (Fig.~\ref{fig:carrier-lock}b).

\begin{figure}[!t]
\centering
\includegraphics[width=\columnwidth]{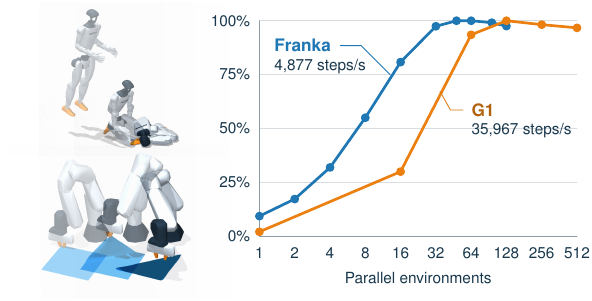}
\caption{G1 landing and Franka folding cloth. Poses are offset horizontally and darken over time.
GPU throughput is normalized by each task's labeled peak with early stopping.}
\label{fig:rollout-scaling}
\end{figure}

\subsection{Parallel simulation throughput}
\label{sec:throughput}
We report aggregate environment steps per second on one
NVIDIA RTX PRO 6000 Blackwell Workstation Edition GPU
unless noted. GPU times include trajectory
recording but exclude initialization and graph capture.

\subsubsection{Humanoid drop and cloth folding} The floating base and 29 revolute joints give
G1 35 degrees of freedom. EnJade represents its
30 moving links with 360 affine coordinates. We simulate
100 steps at 50\,Hz, with ground contact enabled and
self-contact disabled.

For Franka, we use the setup in Sec.~\ref{sec:cloth-grasping}
and time the complete 600-step fold. Table~\ref{tab:cloth-throughput}
covers only closure and a separate transport replay on the RTX 4060 Laptop.

Both use Hybrid DAT with a $5\times10$ budget and line search
only for Franka. As in B-IPC~\citep{luo2026bipc}, each environment decides independently when to stop. We use an outer speed threshold
of $0.01$\,m/s and a relative PCG tolerance of $10^{-4}$.

With early stopping, Franka reached 97\% of its peak
throughput at 32 environments. G1 reached 94\% at 64
(Fig.~\ref{fig:rollout-scaling}). Increasing the batch size
further provided little benefit. In Franka, early stopping
saved only three of 3,000 outer iterations per fold. All
environments held the cloth until the release command.

At 64 environments, Franka reached 4,988 GPU steps/s
with the fixed budget and 4,252 steps/s including control
and synchronization.

\subsubsection{Cloth under impact, compression and rotation}
We compare throughput over a complete impact with throughput
during sustained contact (Table~\ref{tab:cloth-windows}).
We repeat the box impact in Sec.~\ref{sec:box-impact}.
Throughput plateaued as the batch grew. All replicas matched
the single-environment trajectory.

\begin{figure}[H]
\centering
\setlength{\tabcolsep}{0pt}
\begin{tabular*}{\columnwidth}{@{\extracolsep{\fill}}cccc@{}}
\includegraphics[width=.225\columnwidth]{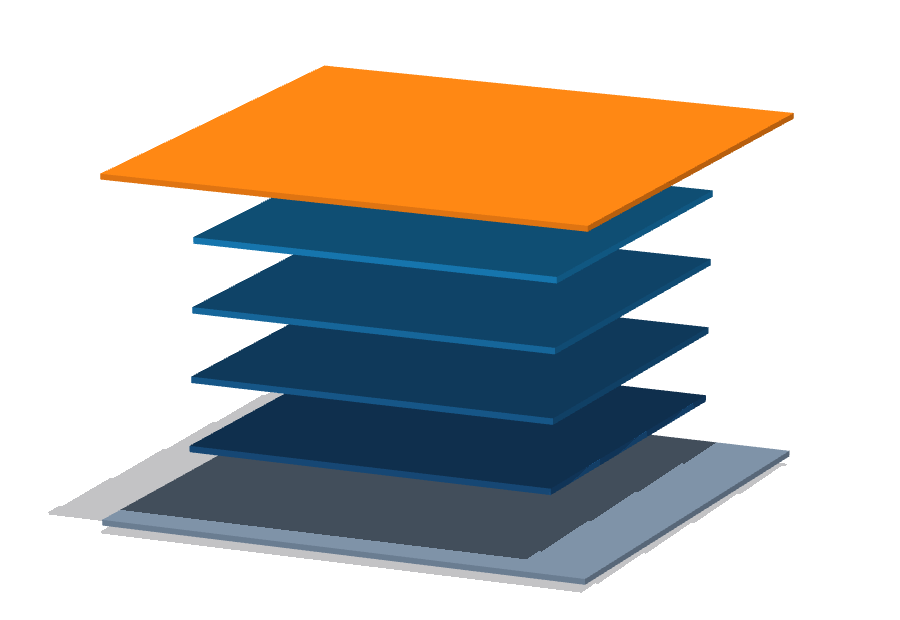}&
\includegraphics[width=.245\columnwidth]{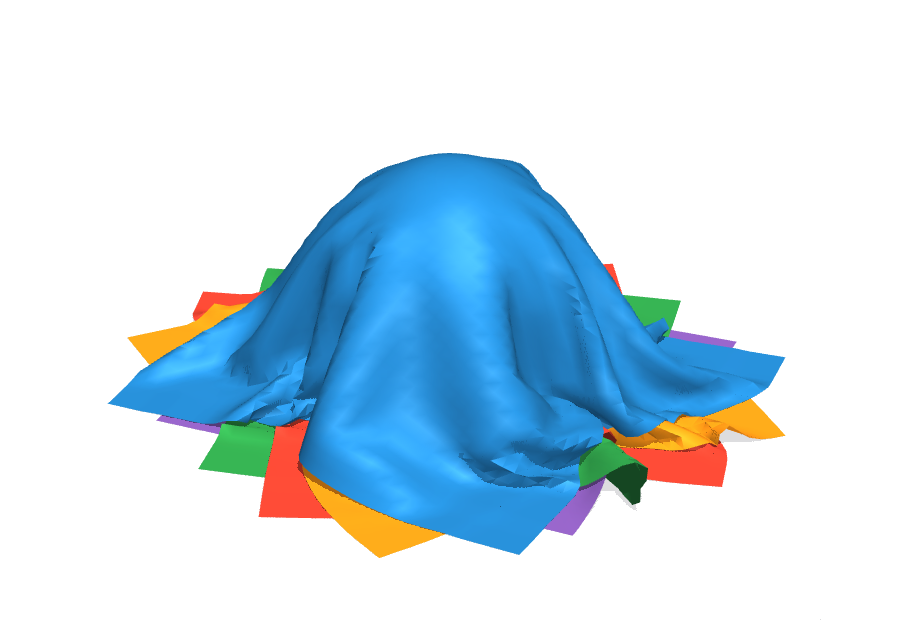}&
\includegraphics[width=.245\columnwidth]{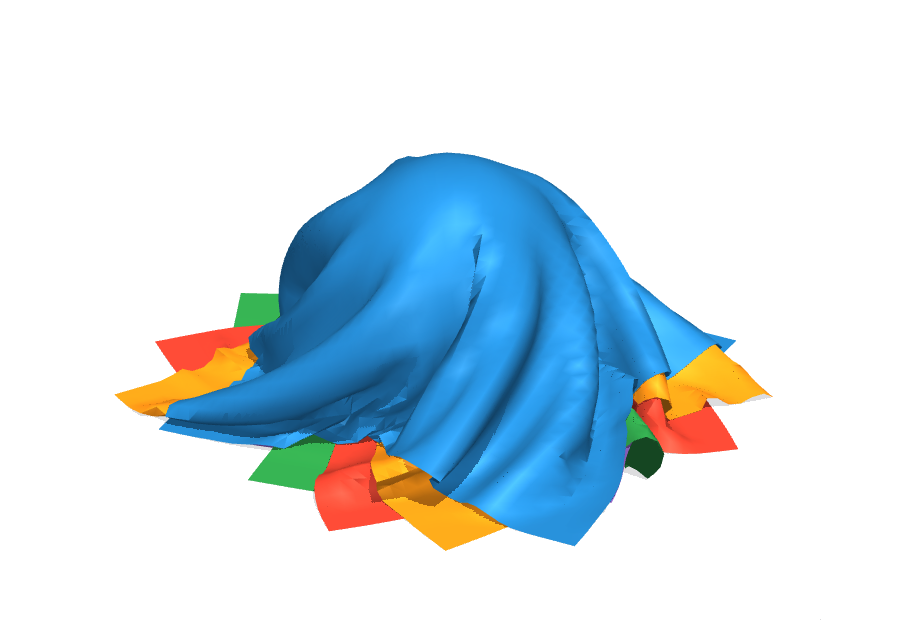}&
\includegraphics[width=.245\columnwidth]{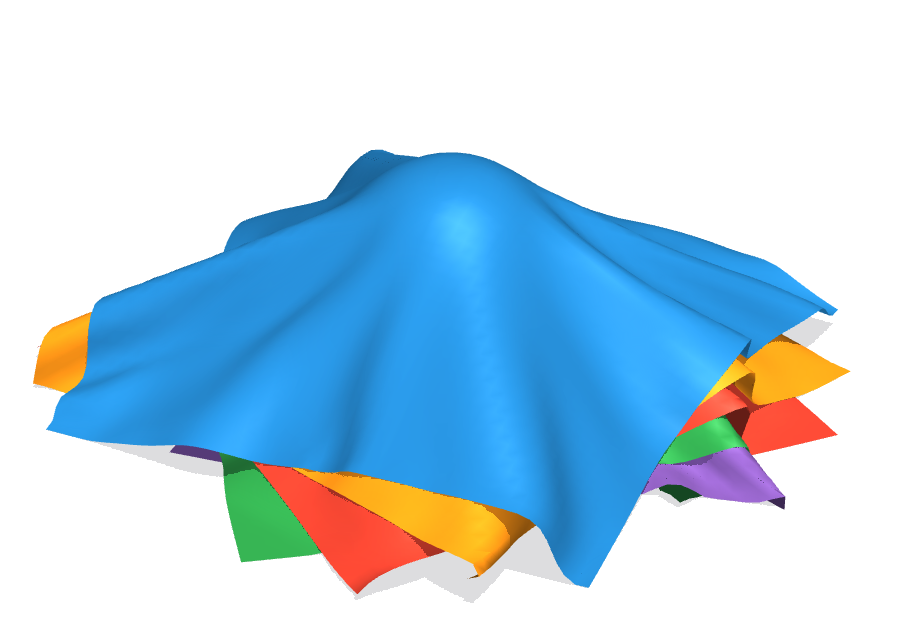}\\
\footnotesize Compression & \footnotesize Sphere A & \footnotesize Sphere B & \footnotesize Sphere C
\end{tabular*}
\caption{Left, four sheets separated for visibility. The plates compress one $31\times31$ sheet or four $25\times25$ sheets (2,883 or 7,500 free coordinates). Right, three stages of five $51\times51$ sheets draped over a rotating sphere of radius 0.2\,m (39,015 free coordinates).}
\label{fig:cloth-loading}
\end{figure}

For sustained contact, prescribed plates compress the cloth
or a rotating sphere drives five draped sheets (Fig.~\ref{fig:cloth-loading}).
Both tests use 1\,mm thick cloth with Young's modulus 52\,kPa.
Early stopping saved the most work on a single sheet.
Stacking sheets required more PCG iterations per solve.

\begin{table}[H]
\centering
\caption{Aggregate throughput (steps/s) at the batch size
that maximized fixed-budget throughput for each task.}
\label{tab:cloth-windows}
\footnotesize
\setlength{\tabcolsep}{3pt}
\begin{tabular*}{\columnwidth}{@{\extracolsep{\fill}}lrrrr@{}}
\hline
Task & Envs. & Fixed & Early stop & Change \\
\hline
Box impact & 256 & 15,106 & \multicolumn{2}{c}{Fixed only}\\
\hline
One sheet & 64 & 2,711 & 18,492 & $+582$\%\\
Four sheets & 8 & 845 & 2,281 & $+170$\%\\
\hline
Sphere A & 8 & 268 & 471 & $+76$\%\\
Sphere B & 8 & 215 & 191 & $-11$\%\\
Sphere C & 8 & 244 & 235 & $-4$\%\\
\hline
\end{tabular*}\par
\parbox{\columnwidth}{Impact uses GPU time over the full 2\,s rollout.
Compression and rotation use wall time over two 32-step windows
at 300\,Hz ($15\times20$), each after eight warm-up steps.}
\end{table}

PCG exhausted its budget in all three rotation windows. Early stopping improved
throughput in A but reduced it in B and C at the same batch size.

\begin{figure}[H]
\centering
\begin{tabular*}{\columnwidth}{@{\extracolsep{\fill}}ccc@{}}
\includegraphics[width=.30\columnwidth]{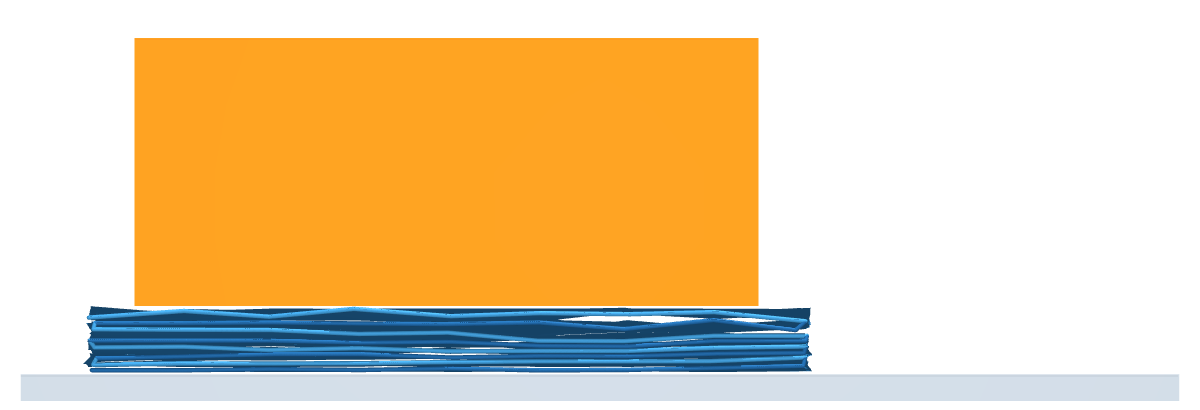}&
\includegraphics[width=.30\columnwidth]{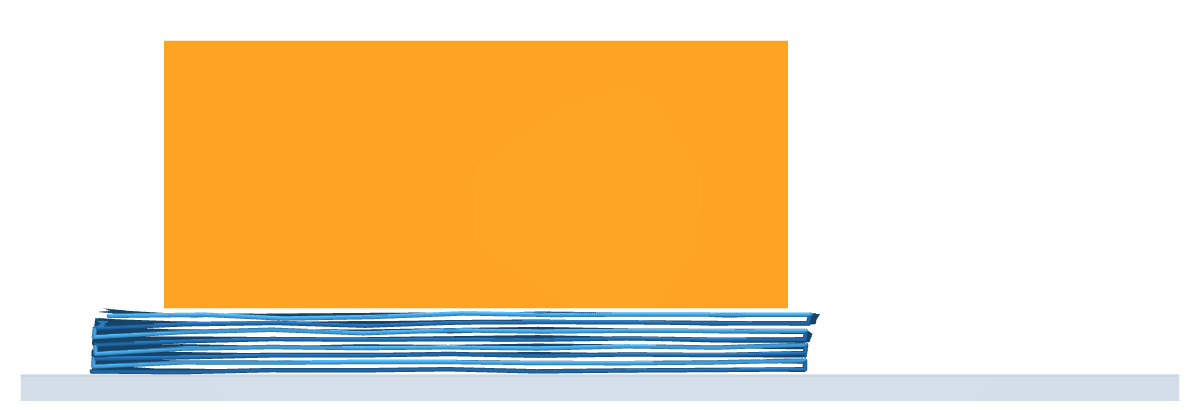}&
\includegraphics[width=.30\columnwidth]{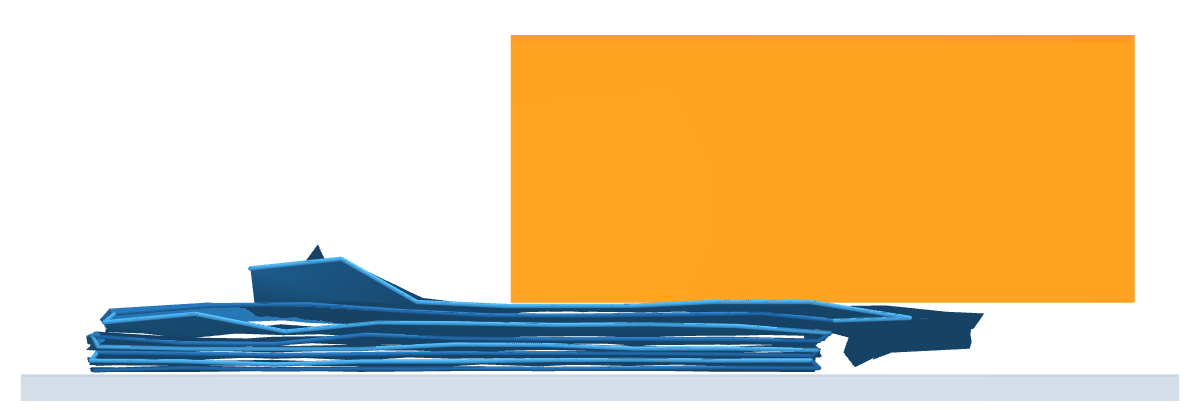}\\
\footnotesize Before drag & \footnotesize Global CCD & \footnotesize Hybrid DAT
\end{tabular*}
\par
\includegraphics[width=\columnwidth]{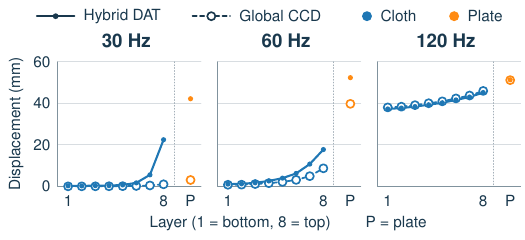}
\caption{Side views at 30\,Hz. Curves show the mean
net displacement along the drag axis by initial layer. Isolated
markers show the plate displacement.}
\label{fig:drag-cloth}
\end{figure}

\subsubsection{Dragging a folded sheet}
A sliding plate presses an eight-layer fold against the ground
under gravity. The sheet has 936 vertices, 1,704 triangles
and a Young's modulus of 100\,kPa. The compliant layer is
0.5\,mm thick.

After 0.5\,s of settling, we command a 60\,mm translation
over 0.75\,s and hold for 0.25\,s. Both methods use $5\times10$.

At 120\,Hz, both methods moved the entire sheet.
At 30\,Hz, Hybrid DAT moved the top layer by 22.48\,mm
but the bottom layer by only 0.28\,mm (Fig.~\ref{fig:drag-cloth}). Larger $h$ strengthens elastic coupling relative to
$\mathbf M/h^2$ in~\eqref{eq:ie-problem}, potentially worsening conditioning and slowing PCG.
Since one unresolved contact can limit the global CCD step,
avoiding locking may require a more accurate solve.

\section{Conclusion}
In this work, we presented EnJade for simulating contact between
articulated robots and deformable objects. EnJade retains the full dynamics trial and jointly truncates link and
vertex displacements under contact and joint constraints. Our experiments demonstrate
the importance of preventing penetration in robotic manipulation and
show that EnJade mitigates locking in standard DAT.
The appendix evaluates GPU optimizations.

\section*{Acknowledgments}
\PreprintFunding
\microtypesetup{activate=true}
\bibliographystyle{plainnat}
\bibliography{references}

@article{li2020ipc,
  author = {Li, Minchen and Ferguson, Zachary and Schneider, Teseo and Langlois, Timothy and Zorin, Denis and Panozzo, Daniele and Jiang, Chenfanfu and Kaufman, Danny M.},
  title = {Incremental Potential Contact: Intersection- and Inversion-Free, Large-Deformation Dynamics},
  journal = {ACM Transactions on Graphics},
  volume = {39},
  number = {4},
  articleno = {49},
  year = {2020},
  doi = {10.1145/3386569.3392425}
}

@article{li2021cipc,
  author = {Li, Minchen and Kaufman, Danny M. and Jiang, Chenfanfu},
  title = {Codimensional Incremental Potential Contact},
  journal = {ACM Transactions on Graphics},
  volume = {40},
  number = {4},
  articleno = {170},
  year = {2021}
}

@article{zheng2026barrierfree,
  author = {Zheng, Juntian and Luo, Zhaofeng and Li, Minchen},
  title = {Robust and Efficient Penetration-Free Elastodynamics without Barriers},
  journal = {ACM Transactions on Graphics},
  year = {2026},
  doi = {10.1145/3811035}
}

@article{luo2026flash,
  author = {Luo, Siyuan and Zhou, Bingyang and Zhang, Chong and Liu, Xin and Huang, Zhenhao and Yang, Gang and Han, Zhengtao and Hu, Xiaotian and Yang, Eric and Yu, Rymon and Zeng, Ziqiu and Shi, Fan},
  title = {{FLASH}: Fast Learning via {GPU}-Accelerated Simulation for High-Fidelity Deformable Manipulation in Minutes},
  journal = {arXiv preprint arXiv:2604.17513},
  year = {2026}
}

@inproceedings{chen2026dat,
  author = {Chen, Anka He and Hsu, Jerry and Ayman, Youssef and Macklin, Miles},
  title = {Divide and Truncate: A Penetration and Inversion Free Framework for Coupled Multi-physics System},
  booktitle = {ACM SIGGRAPH 2026 Conference Papers},
  articleno = {153},
  year = {2026},
  doi = {10.1145/3799902.3811143}
}

@article{hwangbo2018contact,
  author = {Hwangbo, Jemin and Lee, Joonho and Hutter, Marco},
  title = {Per-Contact Iteration Method for Solving Contact Dynamics},
  journal = {IEEE Robotics and Automation Letters},
  volume = {3},
  number = {2},
  pages = {895--902},
  year = {2018}
}

@inproceedings{carpentier2024contact,
  author = {Carpentier, Justin and Le Lidec, Quentin and Montaut, Louis},
  title = {From Compliant to Rigid Contact Simulation: A Unified and Efficient Approach},
  booktitle = {Robotics: Science and Systems},
  doi = {10.15607/RSS.2024.XX.108},
  year = {2024}
}

@article{macklin2019nonsmooth,
  author = {Macklin, Miles and Erleben, Kenny and M{\"u}ller, Matthias and Chentanez, Nuttapong and Jeschke, Stefan and Makoviychuk, Viktor},
  title = {Non-smooth Newton Methods for Deformable Multi-body Dynamics},
  journal = {ACM Transactions on Graphics},
  year = {2019},
  doi = {10.1145/3338695}
}

@article{lan2022abd,
  author = {Lan, Lei and Kaufman, Danny M. and Li, Minchen and Jiang, Chenfanfu and Yang, Yin},
  title = {Affine Body Dynamics: Fast, Stable and Intersection-free Simulation of Stiff Materials},
  journal = {ACM Transactions on Graphics},
  volume = {41},
  number = {4},
  articleno = {67},
  year = {2022},
  doi = {10.1145/3528223.3530064}
}

@article{lemke1954dual,
  author = {Lemke, C. E.},
  title = {The Dual Method of Solving the Linear Programming Problem},
  journal = {Naval Research Logistics Quarterly},
  volume = {1}, pages = {36--47}, year = {1954},
  doi = {10.1002/nav.3800010107}
}

@techreport{maros2001pricing,
  author = {Maros, Istv\'{a}n},
  title = {A General Pricing Scheme for the Simplex Method},
  institution = {Department of Computing, Imperial College London},
  number = {2001/3}, year = {2001}
}

@article{huangfu2018parallel,
  author = {Huangfu, Q. and Hall, J. A. J.},
  title = {Parallelizing the Dual Revised Simplex Method},
  journal = {Mathematical Programming Computation},
  volume = {10}, pages = {119--142}, year = {2018},
  doi = {10.1007/s12532-017-0130-5}
}

@article{zeng2025fast,
  author = {Zeng, Ziqiu and Luo, Siyuan and Shi, Fan and Zhang, Zhongkai},
  title = {{Fast But Accurate}: A Real-Time Hyperelastic Simulator with Robust Frictional Contact},
  journal = {ACM Transactions on Graphics},
  volume = {44}, number = {4}, pages = {88:1--88:19}, year = {2025},
  doi = {10.1145/3730834}
}

@article{bouaziz2014projective,
  author = {Bouaziz, Sofien and Martin, Sebastian and Liu, Tiantian and Kavan, Ladislav and Pauly, Mark},
  title = {Projective Dynamics: Fusing Constraint Projections for Fast Simulation},
  journal = {ACM Transactions on Graphics},
  volume = {33}, number = {4}, pages = {154:1--154:11}, year = {2014},
  doi = {10.1145/2601097.2601116}
}

@article{chen2025ogc,
  author = {Chen, Anka He and Hsu, Jerry and Liu, Ziheng and Macklin, Miles and Yang, Yin and Yuksel, Cem},
  title = {Offset Geometric Contact},
  journal = {ACM Transactions on Graphics},
  volume = {44}, number = {4}, pages = {160:1--160:21},
  year = {2025}, doi = {10.1145/3731205}
}

@inproceedings{todorov2014convex,
  author = {Todorov, Emanuel},
  title = {Convex and Analytically-Invertible Dynamics with Contacts and Constraints: Theory and Implementation in {MuJoCo}},
  booktitle = {IEEE International Conference on Robotics and Automation},
  year = {2014}
}

@article{giles2025avbd,
  author = {Giles, Chris and Diaz, Elie and Yuksel, Cem},
  title = {Augmented Vertex Block Descent},
  journal = {ACM Transactions on Graphics},
  volume = {44}, number = {4}, pages = {90:1--90:12},
  year = {2025}, doi = {10.1145/3731195}
}

@misc{newton2025,
  author = {{The Newton Contributors}},
  title = {{Newton}: {GPU}-Accelerated Physics Simulation for Robotics and Simulation Research},
  year = {2025},
  url = {https://github.com/newton-physics/newton}
}

@misc{mochi2026,
  author = {{The Mochi Team}},
  title = {An Implicit Physics Engine for Contact-Rich Simulation},
  year = {2026},
  note = {Project SuperDex software}
}

@book{schrijver1986theory,
  author = {Alexander Schrijver},
  title = {Theory of Linear and Integer Programming},
  publisher = {Wiley},
  year = {1986}
}

@inproceedings{ma2024eureka,
  author = {Ma, Yecheng Jason and Liang, William and Wang, Guanzhi and Huang, De-An and Bastani, Osbert and Jayaraman, Dinesh and Zhu, Yuke and Fan, Linxi and Anandkumar, Anima},
  title = {{Eureka}: Human-Level Reward Design via Coding Large Language Models},
  booktitle = {International Conference on Learning Representations},
  year = {2024}
}

@inproceedings{deshpande2026molmobot,
  title={{MolmoB0T}: Large-Scale Simulation Enables Zero-Shot Manipulation},
  author={Abhay Deshpande and Maya Guru and Rose Hendrix and Snehal Jauhri and Ainaz Eftekhar and Rohun Tripathi and Max Argus and Jordi Salvador and Haoquan Fang and Matthew Wallingford and Wilbert Pumacay and Yejin Kim and Quinn Pfeifer and Ying-Chun Lee and Piper Wolters and Omar Rayyan and Mingtong Zhang and Jiafei Duan and Karen Farley and Winson Han and Eli Vanderbilt and Dieter Fox and Ali Farhadi and Georgia Chalvatzaki and Dhruv Shah and Ranjay Krishna},
  booktitle={10th Annual Conference on Robot Learning},
  year={2026}
}

@article{chen2024vbd,
  author = {Chen, Anka He and Liu, Ziheng and Yang, Yin and Yuksel, Cem},
  title = {Vertex Block Descent},
  journal = {ACM Transactions on Graphics},
  volume = {43}, number = {4}, year = {2024}
}

@article{luo2026bipc,
  author = {Luo, Zhaofeng and Lu, Xinyu and Jayanti, Lalit and Duburcq, Alexis and Wang, Tsun-Hsuan and Qiao, Yi-Ling and Li, Minchen},
  title = {Sharing Structure, Not Decisions: Batched Incremental Potential Contact for Robot Rollouts},
  journal = {arXiv preprint arXiv:2611.39802},
  year = {2026}
}
\clearpage
\microtypesetup{activate=false}
\appendix[GPU Implementation]
\label{app:gpu}
\subsection{Parallel execution}
Environments share mesh topology but have independent
CUDA streams, solver states and stopping tests. CUDA graphs
execute the solver loops. The host batches inverse kinematics
at control updates.

\subsection{Resident PCG}
\begin{figure}[H]
\centering
\includegraphics[width=\columnwidth]{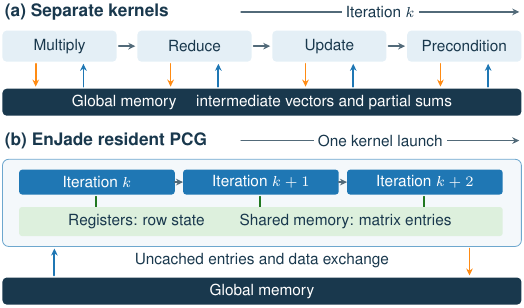}
\caption{Data movement in PCG. Separate kernels exchange intermediate
results through global memory. A resident kernel retains row state
across iterations. Blue arrows denote reads and orange arrows writes.}
\label{fig:resident-pcg}
\end{figure}

A single kernel retains the solution, residual and search
direction in registers across PCG iterations. Shared memory
caches frequently used matrix entries (Fig.~\ref{fig:resident-pcg}).

We split each Franka solve across kernel launches while
keeping the PCG budget fixed and early stopping disabled.
Each split requires saving and restoring vectors and
reloading matrix entries. Keeping the solve resident improved
throughput across all tested batch sizes without changing
the recorded trajectories (Table~\ref{tab:implementation-throughput}).

\begin{table}[H]
\centering
\caption{Full-rollout throughput on the RTX PRO 6000 (steps/s).
Each row compares one change within the same build.}
\label{tab:implementation-throughput}
\footnotesize
\begin{tabular*}{\columnwidth}{@{\extracolsep{\fill}}lrrrr@{}}
\hline
Task & Envs. & Before & After & Gain \\
\hline
\multicolumn{5}{@{}l}{\emph{One launch per PCG iteration $\to$ one per solve}}\\
Franka fold & 1 & 287 & 318 & $+10.7$\%\\
Franka fold & 64 & 3,679 & 4,254 & $+15.6$\%\\
\hline
\multicolumn{5}{@{}l}{\emph{BVH traversal $\to$ hybrid search}}\\
Eight-layer drag & 1 & 105 & 198 & $+88.7$\%\\
Franka fold & 1 & 319 & 372 & $+16.3$\%\\
\hline
\multicolumn{5}{@{}l}{\emph{Hash grid $\to$ box scan}}\\
Franka fold & 64 & 4,457 & 4,985 & $+11.8$\%\\
\hline
\end{tabular*}
\parbox{\columnwidth}{Throughput uses GPU time for folding and wall time for dragging.}
\end{table}

\newpage
\subsection{Hybrid broad phase}
\begin{figure}[H]
\centering
\includegraphics[width=\columnwidth]{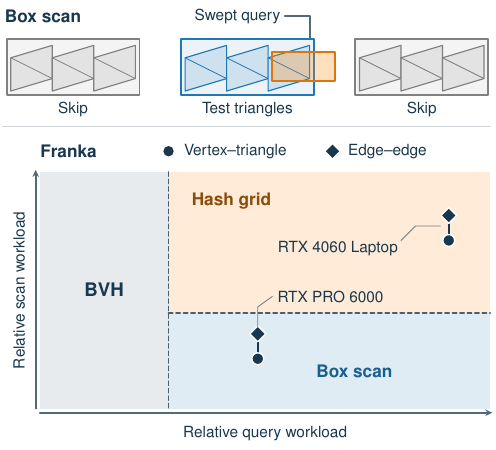}
\caption{A box scan skips both outer groups because their boxes
do not overlap the swept query. Below, the same Franka mesh
leads to different search choices on two GPUs.}
\label{fig:hybrid-broad}
\end{figure}

Environments sharing topology reuse candidate pairs within
a conservative motion envelope. Each tests its own geometry.
When the envelope is exceeded, small query sets use a bounding
volume hierarchy (BVH). Larger sets use a box scan or a hash
grid (Fig.~\ref{fig:hybrid-broad}).

A box scan tests bounding boxes of nearby triangle or edge
groups in parallel. Only overlapping groups need individual
tests. Hashing restricts tests to nearby cells but adds grid
construction and lookup costs. The scan was faster for dragging
and folding, while hashing was faster for the larger cloth drop.

\subsection{Independent episode resets}
Frequent G1 resets increase time in free fall and reduce
ground contact. For equal-length episodes, staggering resets
reduced throughput most in smaller batches
(Table~\ref{tab:random-reset}). Timings exclude mask generation
and initialization at the assigned phase.

\begin{table}[H]
\centering
\caption{G1 throughput and reset time per batch step.
Medians over three 100-step runs.}
\label{tab:random-reset}
\footnotesize
\begin{tabular*}{\columnwidth}{@{\extracolsep{\fill}}lrrrr@{}}
\hline
 & \multicolumn{2}{c}{128 environments} & \multicolumn{2}{c}{512 environments} \\
\cline{2-3}\cline{4-5}
Reset schedule & Steps/s & $\mu$s & Steps/s & $\mu$s \\
\hline
No resets & 30,767 & --- & 32,190 & --- \\
Random, 1\% & 27,235 & 16.5 & 32,639 & 33.0 \\
Random, 5\% & 30,747 & 18.7 & 37,124 & 36.5 \\
Random, 10\% & 34,233 & 20.8 & 38,444 & 51.6 \\
Random, 25\% & 45,782 & 31.4 & 41,856 & 137.9 \\
\hline
100 steps, sync. & 30,702 & 10.9 & 32,109 & 32.2 \\
100 steps, offset & 24,743 & 16.8 & 30,844 & 32.5 \\
20 steps, sync. & 47,042 & 16.3 & 39,031 & 54.9 \\
20 steps, offset & 38,169 & 19.1 & 37,360 & 36.5 \\
\hline
\end{tabular*}
\end{table}

\end{document}